\PassOptionsToPackage{table}{xcolor}

\documentclass[sigconf]{aamas}

\usepackage{balance}   
\usepackage{amsmath}
\usepackage{booktabs}
\usepackage{graphicx}
\usepackage{algorithm}
\usepackage{algpseudocode}
\usepackage{multirow}

\newcommand{\gain}[1]{\,\textcolor{blue}{$\uparrow$#1}}
\newcommand{\loss}[1]{\,\textcolor{red}{$\downarrow$#1}}
\newcommand{\nodiff}{\,\textcolor{black!45}{0.0}}

\makeatletter
\gdef\@copyrightpermission{
  \begin{minipage}{0.2\columnwidth}
   \href{https://creativecommons.org/licenses/by/4.0/}{\includegraphics[width=0.90\textwidth]{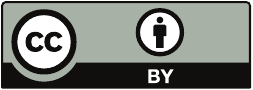}}
  \end{minipage}\hfill
  \begin{minipage}{0.8\columnwidth}
   \href{https://creativecommons.org/licenses/by/4.0/}{This work is licensed under a Creative Commons Attribution International 4.0 License.}
  \end{minipage}
  \vspace{5pt}
}
\makeatother

\setcopyright{ifaamas}
\acmConference[AAMAS 2027]{Proc.\@ of the 26th International Conference
on Autonomous Agents and Multiagent Systems (AAMAS 2027)}{3--7 May 2027}{Hanoi, Vietnam}{M.~Baldoni, F.~Fang, W.~Yeoh, N.~Yorke-Smith (eds.)}
\copyrightyear{2027}
\acmYear{2027}
\acmDOI{}
\acmISBN{}

\submissionType{Research Paper Track}

\title[SkillMonitor: Applicability-Driven Dynamic Skill Injection for LLM Agents]{SkillMonitor: Applicability-Driven Dynamic Skill Injection for LLM Agents}

\author{Xi Wang}
\affiliation{%
  \institution{Beijing Institute of Technology}
  \city{Beijing}
  \country{China}}
\email{xiwangai@bit.edu.cn}

\author{Chunxiao Gao}
\affiliation{%
  \institution{Beijing Institute of Technology}
  \city{Beijing}
  \country{China}}
\email{gao\_chunxiao@bit.edu.cn}

\author{Haixin Feng}
\affiliation{%
  \institution{Beijing Institute of Technology}
  \city{Beijing}
  \country{China}}
\email{1120241137@bit.edu.cn}

\author{Bo Yan}
\affiliation{%
  \institution{Beijing Institute of Technology}
  \city{Beijing}
  \country{China}}
\email{yanbo@bit.edu.cn}

\author{Hongyi Su}
\affiliation{%
  \institution{Beijing Institute of Technology}
  \city{Beijing}
  \country{China}}
\email{henrysu@bit.edu.cn}

\author{Yang Chen}
\authornote{Corresponding author.}
\affiliation{%
  \institution{Shanghai Artificial Intelligence Laboratory}
  \city{Shanghai}
  \country{China}}
\email{yang.chen.csphd@gmail.com}

\renewcommand{\shortauthors}{Xi Wang et al.}

\begin{abstract}
Reusable skills enhance LLM agents by supplying external procedures distilled from prior executions. However, most existing methods inject skills globally before execution, failing to adapt to changing observations during agent–environment interaction. Several recent methods retrieve skills at each step, but rely on proxies such as skill–context similarity or model uncertainty rather than the applicability of a skill to the current step, limiting injection precision. To this end, we propose SkillMonitor, which enables applicability-driven dynamic skill injection. In the offline stage, SkillMonitor mines failure trajectories to extract useful skills and summarize their applicable context features, which are then used to synthesize data with explicit skill–context applicability signals for training a lightweight 0.6B cross-encoder monitor. In the online stage, this monitor dynamically decides at each step whether to inject a skill, with an LLM judge verifying the decision. Experiments with Qwen3.5-9B and DeepSeek-V4-Flash on AppWorld, GAIA, BFCL-V3, and $\tau^2$-bench show that SkillMonitor achieves relative gains of 9.4\% and 3.1\% in macro-averaged task completion over progressive disclosure, respectively, while matched cost comparisons on Qwen3.5-9B show that it uses 22--35\% fewer tokens and 48--59\% less execution time than a strong dynamic experience-injection baseline while improving average task completion rate by 4.70 percentage points.
\end{abstract}


\newcommand{\BibTeX}{\rm B\kern-.05em{\sc i\kern-.025em b}\kern-.08em\TeX}

\begin{document}




\maketitle


\section{Introduction}

Reusable skills allow large language model (LLM) agents to reuse procedures distilled from previous executions~\cite{voyager,expel,reflexion}. Such procedures are particularly valuable for long-horizon tasks, where a small mistake can propagate through the remainder of an episode~\cite{llmagentsurvey,coala}. However, the value of a skill not only depends on its content, but also depends on whether the current state satisfies the skill's preconditions~\cite{strips,options}. So skill injection is not only a retrieval problem~\cite{rag,dpr}, but can also be regarded step-level decision about when a procedure is applicable.

Existing approaches make reusable skills available either at the start of a task or through progressive loading during execution~\cite{awm,agentskills}. Global exposure cannot respond to observations that arise later, while progressive loading relies on the actor to recognize when a skill is needed. Recent step-level methods improve this timing by using signals such as skill--context similarity~\cite{dpr,colbert}, model uncertainty~\cite{uncertainty}, or estimated utility~\cite{d2skill,sgdr,expseek}. These signals do not necessarily establish whether a skill's preconditions hold for the actor's current proposed action. Consequently, a skill may be injected prematurely or missed when its need becomes apparent only after a new observation.

This distinction is very important in tool-interaction tasks~\cite{toollearning}. Consider the task of finding the most-played song from each album in a user's Spotify library. An agent may incorrectly rank an album's tracks using a public play-count statistic instead of retrieving the user's personal listening history. A skill that instructs the agent to inspect the user's listening data is applicable to this proposal, but not necessarily to earlier login steps. Conversely, a procedure for using public popularity statistics may be topically related yet inapplicable. The relevant question is therefore not whether a skill matches the task, but whether its applicability condition is satisfied by the current context. 

\begin{figure}[t]
\centering
\includegraphics[width=\columnwidth]{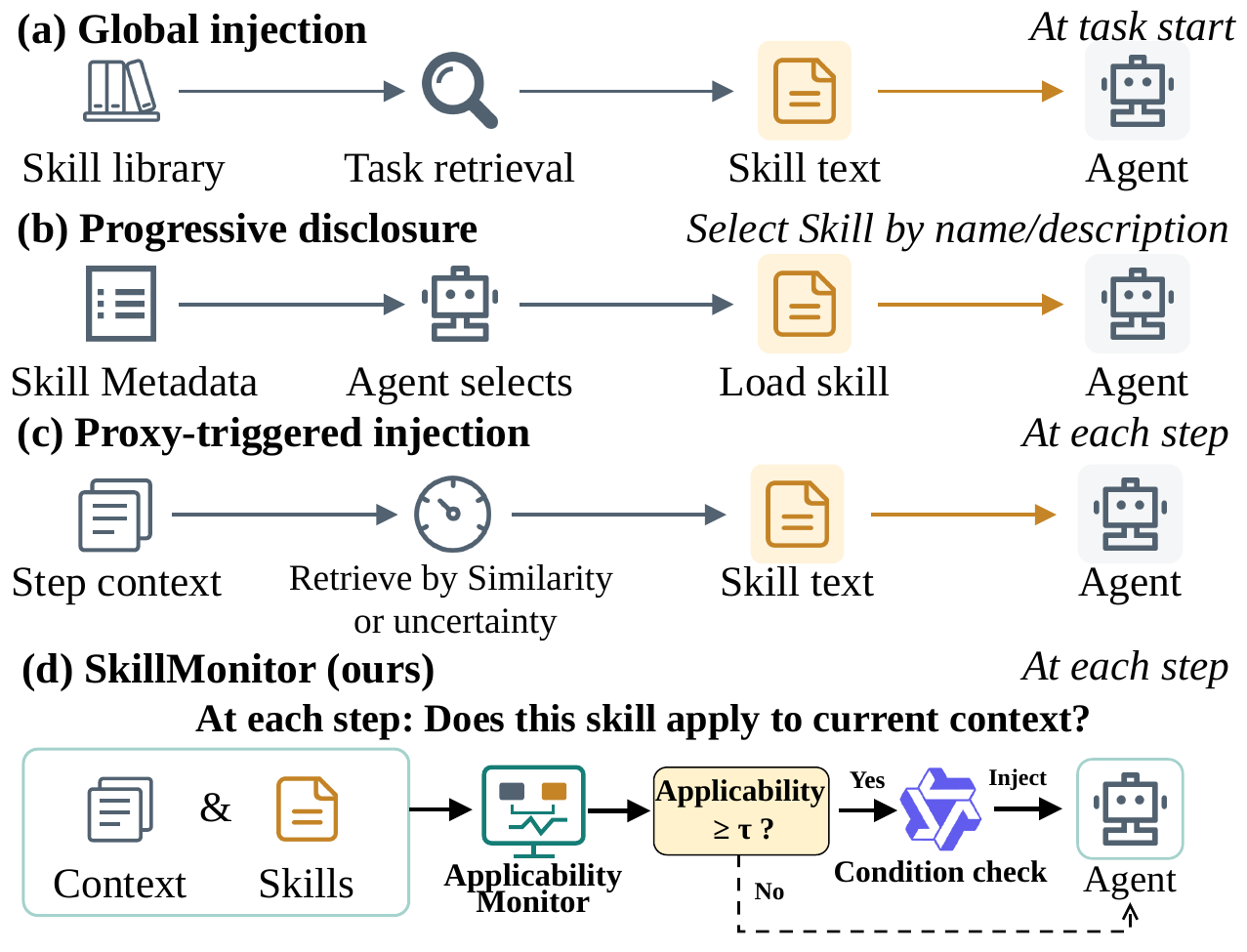}
\caption{Skill access strategies. Global injection supplies a skill at task start; progressive disclosure lets the actor load a skill; proxy-triggered injection uses step-level signals such as similarity or uncertainty. SkillMonitor assesses the applicability of a candidate skill to the current step and verifies it before injection.}
\label{fig:compare}
\end{figure}

We introduce \emph{SkillMonitor}, an applicability-driven framework for dynamic skill injection. SkillMonitor treats applicability as a relation between the current context and candidate skills. The framework has two stages. In the offline stage, it runs the actor without skill injection, attributes failed trajectories to an earliest actionable intervention point~\cite{failureattrib}, and extracts each reusable procedure together with an applicability condition. It then constructs explicit supervision from the extracted trajectories, which consists of positive context--skill pairs, temporal negative pairs and inapplicable-skill negative pairs~\cite{ance,dpr}. These examples train a lightweight 0.6B cross-encoder monitor~\cite{monobert,qwen3embedding}. In the online stage, each time the actor produces a reasoning trace and proposed action~\cite{react}, the monitor evaluates the applicability of candidate skills before the action is executed. If no candidate exceeds a applicability threshold $\tau$, the system abstains and executes the original proposal. Otherwise, an LLM judge further checks whether the candidate's condition is supported by the current context~\cite{mtbench,prometheus2,defer}. If so, an admitted skill is then inserted as a temporary hint, and the same actor revises its reasoning and action before execution~\cite{selfrefine}. Figure~\ref{fig:compare} contrasts SkillMonitor with three common ways of making skills available to an agent.

We evaluate SkillMonitor on AppWorld~\cite{appworld}, GAIA~\cite{gaia}, BFCL-V3~\cite{bfcl}, and $\tau^2$-bench~\cite{tau2bench}, covering interactive applications, general tool use, function calling, and conversational environments. SkillMonitor achieves relative improvements of 9.4\% and 3.1\% in macro-averaged task completion over progressive disclosure with Qwen3.5-9B and DeepSeek-V4-Flash, respectively. On Qwen3.5-9B, matched cost comparisons across GAIA, BFCL-V3, and $\tau^2$-bench show that SkillMonitor uses 22--35\% fewer tokens and 48--59\% less execution time than a strong dynamic experience injection baseline, while improving the average task completion rate by 4.70 percentage points.

Our contributions are summarized as follows:
\begin{itemize}
\item We formulate skill injection as a step-level applicability decision over the current context and candidate skills. This formulation distinguishes whether a skill is applicable at the current step from whether it is merely relevant to the overall task.

\item We propose \emph{SkillMonitor}, an applicability-driven framework for dynamic skill injection. SkillMonitor extracts reusable skills and applicability conditions from failure trajectories to construct explicit applicability supervision for a lightweight cross-encoder monitor, and conducts step-level screening for action revision at runtime.

\item Extensive experiments with Qwen3.5-9B and DeepSeek-V4-Flash demonstrate relative improvements of 9.4\% and 3.1\% over progressive disclosure, and on Qwen3.5-9B it shows 22--35\% lower token usage than a strong baseline while improving task completion rate by 4.70 percentage points.
\end{itemize}


\section{Related Work}
\label{sec:related}

\subsection{Procedural Memory and Skill Libraries}
Previous work has shown that agents can improve their performance by retaining
procedures, feedback, and interaction experience from previous executions.
Reflexion stores verbal feedback from failed attempts to guide future
executions~\cite{reflexion}, while Voyager turns successful discoveries into an
executable skill library for long-horizon tasks~\cite{voyager}. ExpeL extracts
and reuses experience across tasks~\cite{expel}, and Agent Workflow Memory
organizes successful interaction traces into reusable workflows~\cite{awm}.
More recent systems focus on the structure and evolution of skill libraries.
MacLa learns hierarchical procedural memory, LEGOMem builds modular procedural
memory for workflow automation, and SkillX automatically constructs skill
knowledge bases~\cite{macla,legomem,skillx}. CoEvoSkills also uses iterative
verification to evolve skills, while SkillsBench evaluates their transfer
between tasks and domains~\cite{coevoskills,skillsbench}. These methods improve
the way procedural knowledge is acquired, organized, and reused. However, they do not provide an explicit criterion for deciding when a stored procedure is applicable during execution. SkillMonitor addresses this step-level decision by checking the skill's applicability condition against the context before injection.

\subsection{Skill Routing and Injection Strategies}
\label{sec:routing}

A library of reusable procedures raises a routing problem at the boundary with
the executing policy. An agent must determine which procedure to consider for
the current state, and when its content should enter the context. The first
question admits an established formulation in retrieval over large tool and
skill repositories~\cite{toolllm,gorilla,reinvoke,skillrouter}. The second
lacks a comparably settled formulation. Global injection supplies procedural
content at the start of an episode, fixing availability before any observation
arrives~\cite{reflexion,expel,awm}. Progressive disclosure~\cite{agentskills}
exposes descriptions alone and defers loading to the executing model, reducing
the initial context at the cost of delegating selection and timing to the
policy itself, resulting in unreliable selection that rests entirely on the
model's own capability.

Recent methods have moved skill routing from the episode level to the step
level, making selection dynamic. D2Skill~\cite{d2skill} combines skill matching
with learned utility and exploration, while SGDR~\cite{sgdr} conditions
retrieval on the current task and environment state. ExpSeek~\cite{expseek}
uses model uncertainty to trigger experience retrieval, and
SkillsInjector~\cite{skillsinjector} dynamically constructs the skill context
provided to the agent. Other approaches learn invocation policies from
in-policy supervision, preference signals, proactive retrieval objectives, or
counterfactual evidence~\cite{skillgate,selskill,proactagent,skillapt}. These
methods improve the adaptivity of skill routing, but their routing signals do
not necessarily verify whether a particular procedure is applicable to the
current proposed action. ExpActivator~\cite{expactivator} explicitly
distinguishes relevance from applicability. \emph{SkillMonitor} addresses this
issue by training a cross-encoder monitor on applicability supervision
synthesized by the actor self. The resulting monitor screens candidates before action
execution and injects an admitted procedure as a temporary hint before the same
policy revises its reasoning and action.

\section{Preliminaries}
\label{sec:prelim}

\subsection{Agent Framework}
\label{sec:agent}

Consider an agent that solves a task $q$ by interleaving reasoning and
acting~\cite{react}. At step $t$, the actor emits a reasoning trace $r_t$
followed by an action $a_t$, and the environment returns an observation $o_t$,
so that an episode forms the trajectory
\begin{equation}
 \tau=(q,r_1,a_1,o_1,\ldots,r_T,a_T,o_T),
 \label{eq:trajectory}
\end{equation}
where $T$ is the number of steps taken before the episode terminates. The
history $h_t$ contains the task, the preceding interaction, and the latest
observation.

SkillMonitor does not decide interventions at the level of the trajectory.
Before the action at step $t$ is executed, the actor first emits a reasoning
trace $r_t^{(0)}$ and a proposed action $a_t^{(0)}$ without newly injected
guidance. The monitor evaluates this proposal from the context
\begin{equation}
 x_t=(q,h_t,r_t^{(0)},a_t^{(0)}),
 \label{eq:context}
\end{equation}
so that the decision is reached before $a_t^{(0)}$ reaches the environment. If
a skill is admitted, the same actor revises its reasoning and action; only the
selected action is then sent to the environment, which returns the next
observation.

\subsection{Skill Applicability}
\label{sec:applicability}

A skill library $\mathcal{S}$ stores entries $s=(n_s,b_s,c_s)$, where $n_s$ is
a name, $b_s$ is reusable procedural content, and $c_s$ is an applicability
condition. The condition describes the observable situation in which the
procedure is appropriate, including constraints under which it must not be
used, and it is evaluated against the context $x_t$. The content
is written to transfer across tasks rather than to encode the
answer to one failed instance. Only $b_s$ is supplied to the actor after the
skill has been admitted; $c_s$ is used by the monitor and the final
applicability judge.

We define step-level applicability relative to the pre-execution context and
the actor's proposal:
\begin{equation}
 A(x_t,s)=
 \begin{cases}
  1, & \text{if $c_s$ holds},\\
  0, & \text{otherwise}.
 \end{cases}
 \label{eq:applicability}
\end{equation}
This relation is defined on a context--skill pair rather than on the task
alone. So it is sensitive to the current context.


\section{Method}

\begin{figure*}[t]
\centering
\includegraphics[width=\textwidth]{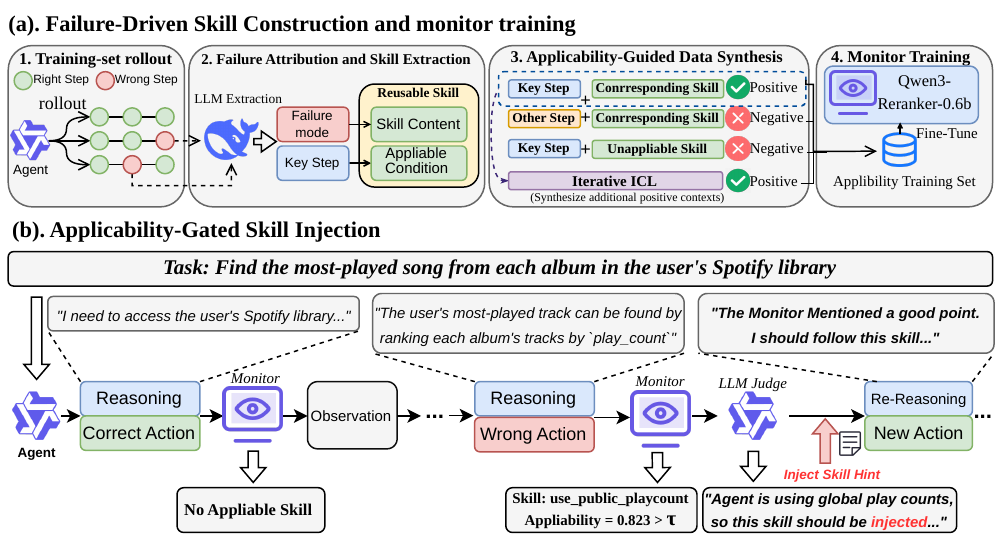}
\caption{Overview of SkillMonitor. (a) An unassisted training rollout is
attributed to a failure mode and a key step, from which a reusable skill is
extracted with its procedural content and applicability condition.
Applicability-guided synthesis then forms four pair classes. A
Qwen3-Reranker-0.6B cross-encoder is fine-tuned on the resulting applicability
training set. (b) A case of applicability-gated skill injection on the Spotify
task, in which the monitor reports no applicable skill at the library-access
step, admits a candidate whose score is $0.823>\tau$ at the step that proposes
ranking tracks by public play count, and the same actor revises its action
before execution.}
\label{fig:overview}
\end{figure*}

This section formally introduces SkillMonitor. The offline stage
turns unassisted training rollouts into reusable skills and
applicability-labeled step--skill pairs, which will be used to train a Qwen3-Reranker-0.6B
cross-encoder monitor. The online stage scores candidate skills before the
actor's proposed action is executed, invokes an LLM judge only when a candidate
exceeds a threshold, and lets the same actor revise its action after an admitted
skill is injected. Sections~\ref{sec:offline} and~\ref{sec:online} present the
two stages in turn, and Figure~\ref{fig:overview} shows the complete pipeline.

\subsection{Offline Construction and Monitor Training}
\label{sec:offline}

\subsubsection{Training-Set Rollout}
\label{sec:rollout}

We first run the actor on the training tasks without skill injection. For
each step we retain the task, the current history, the actor's reasoning, the
proposed action, the resulting observation, and the final task outcome. A
trajectory is represented as $\tau=(z_1,\ldots,z_T)$ with
$z_t=(h_t,r_t,a_t,o_{t+1})$. This rollout provides both the erroneous steps
that precede failed tasks and ordinary steps at which no intervention is
needed. Keeping the complete interaction is important because applicability
depends on the state at the proposed action, not only on the final failure.

\subsubsection{Failure Attribution and Skill Extraction}
\label{sec:extraction}

For each failed trajectory, a teacher LLM performs failure attribution. It
summarizes the failure mode and identifies the earliest actionable intervention
point $t^*$, namely a step at which an additional procedure could have
addressed the observed failure mechanism. The teacher then extracts a
reusable skill
\begin{equation}
 s=(n_s,b_s,c_s),
 \label{eq:skill}
\end{equation}
where $b_s$ is portable procedural guidance and $c_s$ is an applicability
condition over observable context and proposed action. The condition includes
both evidence that the procedure is needed and exclusion conditions that make
the procedure inappropriate. For example, a skill about selecting songs from
personal listening history should require a user-specific listening signal,
and should reject a proposal that ranks tracks by a global public count.

The extraction prompt is constrained to preserve the intervention point and
to separate reusable procedure from instance-specific answers. We validate the
step index, require a non-empty condition and content, and deduplicate skills
that express the same procedure. The resulting library is grounded
in observed failures while its entries are written for reuse on later tasks.

\subsubsection{Applicability-Guided Data Synthesis}
\label{sec:synthesis}

The monitor learns a step-level relation between a pre-execution context and
a candidate skill. We form applicability-labeled pairs
$d_i=(x_i,s_i,y_i)$ with $y_i\in\{0,1\}$. The real intervention point and
its extracted skill give a grounded positive pair
$(x_{t^*},s,1)$. We then construct two complementary negative classes:
(i) \emph{temporal negatives} pair the same skill with nearby steps from the
same trajectory where its condition is not yet satisfied or the actor has
already handled the issue; and (ii) \emph{inapplicable-skill negatives} pair
the intervention context with a different skill whose condition does not hold.
These negatives make the monitor distinguish the required procedure from a
topically related but mistimed or unsuitable one.

Real positives can be sparse because a failed trajectory usually contains only
one actionable intervention point. We use iterative in-context
learning (ICL)~\cite{selfinstruct} to synthesize additional applicable step contexts. Given a skill and its condition, the teacher generates a
new task context, reasoning trace, and proposed action that satisfy the
condition. Each candidate is retained only after condition-consistency,
format, and duplication checks. Accepted positives are
added to the ICL demonstrations for the next round, so later rounds can cover
different surface forms while preserving the same applicability relation.

In our implementation, the real key step $t^*$ contributes one
grounded positive, the steps within a window of $\pm2$ around it contribute the
temporal negatives, four of them per key step, and eight sampled skills
contribute inapplicable-skill negatives per key step. The two negative classes
together are twelve times the grounded positives, and the
inapplicable-skill class is deliberately the larger of the two, twice the
temporal class, because whether a skill applies is the signal the
monitor has to learn more importantly. Synthesis then adds ICL positives until the positives are
half the negatives, which puts that class at five times the grounded positives
and gives a positive-to-negative ratio of $1\!:\!2$.
Table~\ref{tab:synthesis} reports the resulting sizes for every group.

\begin{table}[t]
\centering
\caption{Applicability pairs used to train the Qwen3-Reranker-0.6B monitor, by
benchmark group. Temporal negatives are drawn from a $\pm2$ window around the real key
step and inapplicable-skill negatives from eight sampled skills per key step;
ICL synthesis then raises the positives to half the negatives.}
\label{tab:synthesis}
\small
\renewcommand{\arraystretch}{1.06}
\begin{tabular*}{\columnwidth}{@{\extracolsep{\fill}}lrrrrr@{}}
\toprule
\textbf{Group} & \textbf{Real $+$} & \textbf{Temp $-$} & \textbf{Skill $-$} & \textbf{ICL $+$} & \textbf{Total} \\
\midrule
AppWorld         & 268 & 1072 & 2144 & 1340 & 4824 \\
$\tau^2$ telecom & 50  & 200  & 400  & 250  & 900  \\
$\tau^2$ retail  & 101 & 404  & 808  & 505  & 1818 \\
$\tau^2$ airline & 87  & 348  & 696  & 435  & 1566 \\
GAIA             & 103 & 412  & 824  & 515  & 1854 \\
BFCL-V3          & 339 & 1356 & 2712 & 1695 & 6102 \\
\midrule
Total            & 948 & 3792 & 7584 & 4740 & 17064 \\
\bottomrule
\end{tabular*}
\end{table}

The complete training set is
\begin{equation}
 \mathcal{D}=\mathcal{D}_{\mathrm{real}}^{+}
 \cup\mathcal{D}_{\mathrm{temp}}^{-}
 \cup\mathcal{D}_{\mathrm{skill}}^{-}
 \cup\mathcal{D}_{\mathrm{ICL}}^{+}.
 \label{eq:data}
\end{equation}
We split by task before synthesis and validation, preventing contexts from one
trajectory or its synthetic variants from appearing in both partitions.

\subsubsection{Applicability Monitor Training}
\label{sec:monitor}

We fine-tune a Qwen3-Reranker-0.6B cross-encoder on the serialized pair
$(x,s)$. Its yes/no logits produce an applicability score in $[0,1]$:
\begin{equation}
 m_\theta(x,s)=
 \sigma\!\left(
 \frac{\ell_{\mathrm{yes}}(x,s)-\ell_{\mathrm{no}}(x,s)}{T}
 \right),
 \label{eq:monitor}
\end{equation}
where $T$ is a temperature and $\sigma$ is the logistic function. We train
with binary cross-entropy over Eq.~\ref{eq:data}. The threshold is set to the value
that maximizes F1 on the held-out validation split. A score above the threshold
is therefore a gate to the next decision stage, not an automatic instruction to
inject the skill.

\subsection{Online Applicability-Gated Skill Injection}
\label{sec:online}

\paragraph{Pre-execution applicability screening.}
At every online step, the actor first emits $(r_t^{(0)},a_t^{(0)})$ and the
monitor evaluates the resulting pre-execution context $x_t$. Let $F_t$ denote
skills already injected in the current trajectory. We form the candidate set
\begin{equation}
 C_t=\operatorname{TopK}\!\left(
 \left\{s\in\mathcal{S}\setminus F_t:
 m_\theta(x_t,s)\ge\tau\right\}\right).
 \label{eq:screen}
\end{equation}
If $C_t$ is empty, the system reports ``No Applicable Skill'', bypasses the
LLM judge, executes $a_t^{(0)}$, and waits for the next observation. This
abstention path prevents a related skill from being injected merely because
the task mentions a similar topic.

\paragraph{Conditional hint injection and action revision.}
When $C_t$ is non-empty, the LLM judge receives the current task and history,
the actor's reasoning and proposed action, and each candidate's content and
applicability condition. It returns either one admitted skill or none. The
monitor's score compares a candidate against the step context over the whole
library, so a candidate can clear the threshold while the condition $c_s$ is not
met by the concrete state, and injecting it there would direct the actor away
from its own proposal. The judge reads the condition against that state and
admits a skill only when its condition is supported by the current context and
the proposed action still requires the procedure. If the judge abstains, the original proposal is
executed unchanged.

For an admitted skill $s_t$, the system appends $b_{s_t}$ as a temporary hint
and asks the same actor to generate revised reasoning and action
$(r_t^{(1)},a_t^{(1)})$. A valid revised action replaces the original proposal;
if regeneration fails or cannot be parsed, the hint is discarded and
$a_t^{(0)}$ is executed. After execution, the environment returns $o_{t+1}$,
which is appended to the history and starts the next monitor decision. The
skill is marked as used after a successful revision so that the same procedure
is not repeatedly injected at the same trajectory step.


\begin{algorithm}[t]
\caption{One step of SkillMonitor's online intervention}
\label{alg:skillmonitor}
\begin{algorithmic}[1]
\Require history $h_t$, actor $\pi$, library $\mathcal{S}$, monitor $m_\theta$
\Require judge $J_\phi$, threshold $\tau$, used skills $F_t$
\State $(r_t^{(0)},a_t^{(0)})\gets\pi(h_t)$
\State $x_t\gets(q,h_t,r_t^{(0)},a_t^{(0)})$
\State $a_t\gets a_t^{(0)}$
\State $F_{t+1}\gets F_t$
\State $C_t\gets\operatorname{TopK}(\{s\in\mathcal{S}\setminus F_t:m_\theta(x_t,s)\ge\tau\})$
\If{$C_t\ne\varnothing$} \Comment{otherwise no applicable skill and the judge is bypassed}
  \State $s_t\gets J_\phi(x_t,C_t)$ \Comment{returns \text{none} if no candidate is admitted}
  \If{$s_t\ne\text{none}$}
    \State $(r_t^{(1)},a_t^{(1)})\gets\pi(h_t\oplus\operatorname{hint}(b_{s_t}))$
    \If{$a_t^{(1)}$ is valid}
      \State $a_t\gets a_t^{(1)}$; $F_{t+1}\gets F_t\cup\{s_t\}$
    \EndIf
  \EndIf
\EndIf
\State $o_{t+1}\gets\operatorname{Execute}(a_t)$; update $h_{t+1}$
\end{algorithmic}
\end{algorithm}

Algorithm~\ref{alg:skillmonitor} summarizes the standard pre-execution path.
The benchmark adapters retain this ordering while accommodating their action
formats: the actor proposes, the monitor gates, the judge verifies, and the
same actor revises before execution. Thus the monitor controls when the
additional judge call is made, the judge controls admission, and the actor
remains responsible for the action that reaches the environment.


\section{Experiments}
\label{sec:experiments}

\begin{table*}[t]
\centering
\caption{Task completion (\%) on four benchmark groups, averaged over four
runs. Macro Avg.\ averages the four groups and $\tau^2$ Avg.\ its three
domains. Bold marks the best and underline the second best score in each block;
arrows give the percentage-point change against the no-skill row.}
\label{tab:main}
\small
\renewcommand{\arraystretch}{1.06}
\begin{tabular*}{\textwidth}{@{\extracolsep{\fill}}lllllllll@{}}
\toprule
\multirow{2}{*}{\textbf{Method}} & \multirow{2}{*}{\textbf{AppWorld}} & \multirow{2}{*}{\textbf{GAIA}} & \multirow{2}{*}{\textbf{BFCL-V3}} & \multicolumn{4}{c}{\textbf{$\tau^2$-bench}} & \multirow{2}{*}{\textbf{Macro Avg.}} \\
\cmidrule(lr){5-8}
 & & & & Telecom & Retail & Airline & Avg. & \\
\midrule
\rowcolor{black!8}
\multicolumn{9}{c}{\textit{Qwen3.5-9B}} \\
No skill               & 43.6\nodiff & 59.6\nodiff & 35.2\nodiff & 60.0\nodiff & 79.5\nodiff & \underline{85.5}\nodiff & 75.0\nodiff & 53.4\nodiff \\
One-time injection     & 53.8\gain{10.2} & 47.4\loss{12.2} & 43.0\gain{7.8} & 58.1\loss{1.9} & 84.4\gain{4.9} & 75.0\loss{10.5} & 72.5\loss{2.5} & 54.2\gain{0.8} \\
Progressive disclosure & \underline{54.5}\gain{10.9} & 48.7\loss{10.9} & 50.2\gain{15.0} & \underline{61.3}\gain{1.3} & \textbf{87.5}\gain{8.0} & 81.3\loss{4.3} & \underline{76.7}\gain{1.7} & 57.5\gain{4.2} \\
ExpSeek                & 53.4\gain{9.8} & \underline{61.5}\gain{1.9} & \underline{50.7}\gain{15.5} & 59.7\loss{0.3} & 73.8\loss{5.7} & 77.5\loss{8.0} & 70.3\loss{4.7} & \underline{59.0}\gain{5.6} \\
SkillMonitor (ours)    & \textbf{55.1}\gain{11.5} & \textbf{63.5}\gain{3.9} & \textbf{53.3}\gain{18.1} & \textbf{63.3}\gain{3.3} & \underline{86.9}\gain{7.4} & \textbf{89.4}\gain{3.9} & \textbf{79.9}\gain{4.9} & \textbf{62.9}\gain{9.6} \\
\midrule
\rowcolor{black!8}
\multicolumn{9}{c}{\textit{DeepSeek-V4-Flash}} \\
No skill               & 91.3\nodiff & \underline{78.2}\nodiff & 55.3\nodiff & 59.4\nodiff & \underline{91.9}\nodiff & 81.3\nodiff & \underline{77.5}\nodiff & 75.6\nodiff \\
One-time injection     & 91.8\gain{0.6} & 71.2\loss{7.0} & 51.3\loss{4.0} & 58.1\loss{1.3} & 88.8\loss{3.1} & 77.5\loss{3.8} & 74.8\loss{2.7} & 72.3\loss{3.3} \\
Progressive disclosure & \underline{92.9}\gain{1.6} & 76.9\loss{1.3} & \underline{58.8}\gain{3.5} & \underline{60.0}\gain{0.6} & 88.8\loss{3.1} & \underline{83.8}\gain{2.5} & \underline{77.5}\nodiff & \underline{76.5}\gain{1.0} \\
SkillMonitor (ours)    & \textbf{93.9}\gain{2.7} & \textbf{80.1}\gain{1.9} & \textbf{59.3}\gain{4.0} & \textbf{61.3}\gain{1.9} & \textbf{92.5}\gain{0.6} & \textbf{93.0}\gain{11.7} & \textbf{82.3}\gain{4.7} & \textbf{78.9}\gain{3.3} \\
\bottomrule
\end{tabular*}
\end{table*}

\subsection{Experimental Setup}
\label{sec:setup}

\paragraph{Benchmarks and metrics.}
We evaluate four benchmark groups. AppWorld provides a simulated ecosystem of
applications for interactive coding agents~\cite{appworld}; GAIA evaluates
general assistant tasks involving reasoning and tools~\cite{gaia}; BFCL-V3
evaluates function calling, including multi-turn interactions~\cite{bfcl}; and
$\tau^2$-bench evaluates conversational agents in interactive
environments~\cite{tau2bench}. The Telecom, Retail, and Airline domains of
$\tau^2$-bench are reported separately.

We report the mean task completion rate over four independent
runs of the same configuration that differ only in their random seeds. Scores
are percentages, and higher is better. We summarize the three $\tau^2$-bench
domains by their unweighted mean, and we take the overall score
$\overline{R}$ to be the equal-weight mean of that value and the AppWorld,
GAIA, and BFCL-V3 results.

\paragraph{Configuration.}
The executing model is Qwen3.5-9B or DeepSeek-V4-Flash. On AppWorld,
$\tau^2$-bench, and BFCL-V3 the actor runs with reasoning enabled and
temperature 0.0; on GAIA we adopt the ExpSeek sampling configuration of
temperature 1.0, top-$p$ 0.95, and no reasoning, so that the GAIA comparison
holds the actor's inference settings fixed. The monitor is a
Qwen3-Reranker-0.6B cross-encoder fine-tuned in full on the applicability pairs
of Section~\ref{sec:synthesis}, at a learning rate of $1$--$2\times10^{-5}$ for
two to six epochs depending on the benchmark. We retain the checkpoint with the
highest F1 on the held-out validation split, and at inference that checkpoint
scores every candidate skill at every step before the proposed action is
executed. The offline teacher is a
DeepSeek-V4 model, and the online judge is the same model as the actor, which
admits a candidate only after strict verification. It sees the top-3 skills whose monitor
score clears the threshold, and at
most three skills are injected per trajectory. Every reported number averages
four runs, and the threshold sweep of Section~\ref{sec:budget} and the component
ablations of Section~\ref{sec:ablations} hold all other elements of this
configuration fixed.

\paragraph{Baselines.}
\emph{No skill} runs the executing agent without additional skill guidance.
\emph{One-time injection} supplies skill content at the beginning of execution.
\emph{Progressive disclosure} makes skill descriptions available and leaves
loading the full procedures to the executing model. \emph{ExpSeek} provides an
uncertainty-triggered experience-seeking comparison~\cite{expseek}; its
reported results are available only for Qwen3.5-9B. \emph{SkillMonitor} uses
the monitor--judge admission rule of Section~\ref{sec:online}. Each row uses the same benchmark group and executing-model
configuration within its comparison.

\subsection{Main Results}
\label{sec:results}

\paragraph{Aggregate performance.}
SkillMonitor attains the highest macro-average of any evaluated method under
both executing models, 62.94 with Qwen3.5-9B and 78.90 with DeepSeek-V4-Flash.
Relative to progressive disclosure the gains are 5.42 and 2.37 pp, that is
9.4\% and 3.1\% relative, and relative to the no-skill baseline they are 9.59
and 3.33 pp. The advantage holds at both ends of the capability range
this paper studies, and the proportional gain is largest for the weaker model,
which is where reusable procedural guidance has the most room to help.

\paragraph{Best or near-best on every reported column.}
SkillMonitor is the highest-scoring method in 15 of the 16 benchmark and domain
columns of Table~\ref{tab:main}, and the sixteenth, Retail under Qwen3.5-9B, is
0.6 pp from the best. Under DeepSeek-V4-Flash it leads on all eight columns. The
improvement over the no-skill baseline is uniform, higher in every column under
both executing models, by 3.30 to 18.10 pp with Qwen3.5-9B and by 0.60 to
11.70 pp with DeepSeek-V4-Flash. The largest gains land where the headroom is
largest, 18.10 pp on BFCL-V3 and 11.50 pp on AppWorld for Qwen3.5-9B, and
11.70 pp on the Airline domain for DeepSeek-V4-Flash. Both models also reach
their best $\tau^2$-bench average with SkillMonitor, 79.9 and 82.3 against 76.7
and 77.5 for the strongest baselines.

\paragraph{Comparison with dynamic and static skill access.}
ExpSeek is the strongest baseline on the model where it reports, and
SkillMonitor exceeds it in each of the six shared benchmark and domain columns,
with group-level gains of 1.68 pp on AppWorld, 1.96 pp on GAIA, 2.60 pp on
BFCL-V3, and 9.53 pp on the $\tau^2$-bench average. The static access strategies
fare worse. One-time injection moves the two models in opposite directions,
raising the Qwen3.5-9B macro-average from 53.35 to 54.18 while lowering the
DeepSeek-V4-Flash macro-average from 75.57 to 72.28, whereas SkillMonitor
improves on the no-skill baseline for both. Progressive disclosure is the
stronger of the two static strategies, and it still gains only 4.2 pp of
macro-average on Qwen3.5-9B and 1.0 pp on DeepSeek-V4-Flash, against 9.59 and
3.33 pp for SkillMonitor. The pattern repeats at the domain level, where
SkillMonitor is the only method that improves both the $\tau^2$-bench average
and the Airline domain under both executing models. Section~\ref{sec:ablations}
then isolates how much of this follows from applicability supervision itself
rather than from the rest of the pipeline.

\begin{figure*}[!t]
\centering
\includegraphics[width=\textwidth]{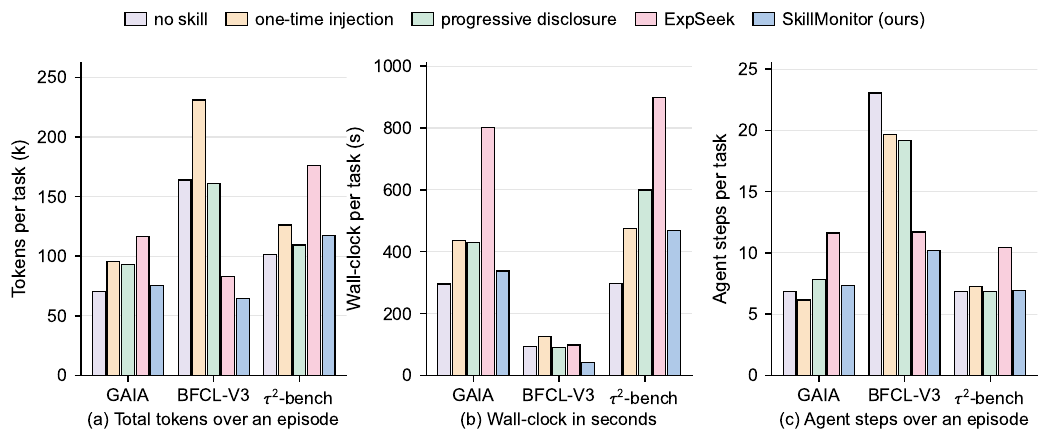}
\caption{Cost per task for the five methods on GAIA, BFCL-V3, and
$\tau^2$-bench, Qwen3.5-9B throughout, with AppWorld omitted because the cost
instrumentation was not run there. The three panels carry different units and
scales; lower is better. Task completion for the same runs is in
Table~\ref{tab:main}.}
\label{fig:cost}
\end{figure*}

\subsection{Ablation Study}
\label{sec:ablations}

Table~\ref{tab:ablations} removes or replaces one component at a time on
AppWorld, holding the actor, the skill library, the data splits, and the seeds
fixed, so that the rows differ only in the component under test. Each row
reports its realized injections and its online judge calls per task alongside
its score, since the variants differ in how much intervention they spend;
without those columns a score difference would be confounded with a difference
in volume.

\begin{table}[t]
\centering
\caption{Ablations on AppWorld. All rows
share the actor, the skill library, the data splits, and the seeds.
Inj./task and Judge/task are realized counts of injected skills and of online
judge calls. $\Delta$ is measured against the full system.}
\label{tab:ablations}
\small
\setlength{\tabcolsep}{4pt}
\renewcommand{\arraystretch}{1.06}
\begin{tabular}{@{}lrr@{\hspace{6pt}}rr@{}}
\toprule
\textbf{Variant} & \textbf{Inj./task} & \textbf{Judge/task} & \textbf{Avg@4} & \textbf{$\Delta$} \\
\midrule
SkillMonitor (full, $\tau=0.30$)  & 0.93 & 3.04  & \textbf{55.08} & --- \\
\quad w/o judge                   & 0.98 & 0.00  & 52.10 & $-2.98$ \\
\midrule
\quad embedding gate, $\tau=0.60$ & 2.21 & 8.10  & 49.14 & $-5.94$ \\
\quad embedding gate, $\tau=0.44$ & 2.98 & 23.40 & 44.96 & $-10.12$ \\
\quad step-shuffled               & 0.85 & 0.00  & 43.77 & $-11.31$ \\
\midrule
No skill                          & 0.00 & 0.00  & 43.60 & $-11.48$ \\
\bottomrule
\end{tabular}
\end{table}

\paragraph{Selection rule at a larger budget.}
The zero-shot embedding gate was swept over its own threshold and given
substantially more budget than the full system. At its higher operating point it
injects 2.98 skills per task, 3.2 times the full system's 0.93, and calls the
judge 23.4 times per task against 3.04; it scores 44.96, ten points below the
full system and 1.36 points above no skill. Its two operating points move
monotonically in the wrong direction, in that raising its budget from 2.21 to
2.98 injections per task \emph{lowers} the score from 49.14 to 44.96. More of this
gate's interventions therefore make performance worse, which rules out the
explanation that the gain merely tracks injection volume.

Held-out gate statistics explain why. On the steps used to calibrate the
monitor, the cross-encoder reaches 0.833 positive recall at a trigger rate of
0.175, whereas the embedding gate reaches 0.099 recall at the same trigger rate;
to approach the cross-encoder's recall it would have to fire on 77.3\% of steps,
at 4.4 times the judge traffic. Most of what it admits is therefore drawn from
steps where the applicability condition does not hold, which is consistent with
its score falling as its budget rises.

\paragraph{Delivery step.}
Shuffling the delivery step while keeping the skill set fixed scores 43.77 at
0.85 injections per task, essentially the full system's dose and with no online
verification at all, so nothing in the comparison restricts the shuffled arm's
budget. The threshold sweep in Figure~\ref{fig:budget} brackets that dose, since
the full system scores 53.38 at 0.69 injections per task and 55.08 at 0.93.
Delivering the same skills at steps
chosen without the condition therefore costs about ten points and returns the
score to the no-skill level. The two failures are independent. The first changes
which candidate is admitted, and the second changes when an admitted candidate
is delivered.

\paragraph{Verification.}
Removing the judge and injecting the top-ranked candidate directly costs 2.98
points at essentially unchanged volume, 0.98 injections per task against 0.93,
so this row isolates verification rather than dose. In the full system the judge
costs 3.04 calls per task, so those 2.98 points are bought with roughly three
verifications per task; the embedding gate spends 23.4 calls per task for
nothing. Without the judge, a candidate the monitor admits at this threshold is
injected on its score alone, including where the condition does not hold in the
concrete state, and the actor then revises around a hint that a reading of the
condition would have refused, which is where the 2.98 points go.

\subsection{Experimental Analyses}
\label{sec:analysis}

\paragraph{Cost and efficiency.}
Figure~\ref{fig:cost} shows three costs that decide whether an intervention
policy is deployable, namely tokens, wall-clock, and trajectory length, for all
five methods, with the three $\tau^2$ domains averaged with equal weight into a
single column as in Table~\ref{tab:main}. Table~\ref{tab:cost-ratio} counts how
often SkillMonitor and ExpSeek intervene, reporting the five benchmark groups
separately. Both are Qwen3.5-9B only, since ExpSeek reports results for that
model alone, and both omit AppWorld, where the cost instrumentation was not
run.

Against the bare agent, SkillMonitor buys its accuracy for a small premium
rather than a large one. On GAIA it spends 75.2k tokens per task against 70.1k,
an increase of 7.3\%, and 338 s against 296 s, while gaining 3.90 points of task
completion. On $\tau^2$-bench it spends 117.3k tokens against 101.7k, an
increase of 15.4\%, and 468 s against 298 s, while gaining 4.87 points.
Trajectory length is nearly unchanged on both, 7.33 steps against 6.88 on GAIA
and 6.93 against 6.82 on $\tau^2$-bench, so the episodes do not grow and the
additional tokens are carried inside them. That is what an admitted hint
produces, since it stays in the context for the remainder of the episode. On
these two groups the method pays a token increase in the single
digits to mid teens for several points of completion, and its wall-clock sits
below every skill baseline and far below ExpSeek.

BFCL-V3 reverses the sign, and it is the one group where SkillMonitor dominates
the bare agent on accuracy and on every cost axis at once. The bare agent
spends 164.0k tokens and 23.06 steps per task there, against 64.5k and 10.20
for SkillMonitor, and 93.9 s against 40.6 s. The method uses 60.7\%
fewer tokens, 55.8\% fewer steps, and 56.8\% less wall-clock to score 18.10
points higher.
The saving comes from the shape of the trajectories rather than from doing less
work at each step. Multi-turn function calling admits long chains of calls that
the bare agent extends without converging, and once an admitted skill supplies
the missing procedure the episode reaches its result and terminates earlier.
The step count is the clearest readout of this, since it falls by more than
half while completion rises by 18.10 points, which rules out the reading that
the saving comes from episodes cut short before they could finish.

The comparison against ExpSeek is one-sided, and Table~\ref{tab:cost-ratio}
isolates the reason. ExpSeek calls its experience model 35.3 times as often as
SkillMonitor injects a skill on BFCL-V3 and 15.9 times as often on the Airline
domain, while on GAIA, Telecom, and Retail it still intervenes 2.5 to 3.1 times
as often. Both columns count the same event, one occasion on which guidance
enters the episode, so the difference lies in how often each system decides to
intervene rather than in how the counts are defined. SkillMonitor spends
guidance at the steps whose applicability condition holds and abstains
elsewhere, whereas ExpSeek pays on every trigger. The saving carries through to
the other axes, where SkillMonitor spends 65--78\% of ExpSeek's tokens and
41--52\% of its wall-clock on the three groups of Figure~\ref{fig:cost} and
still scores higher on all three. ExpSeek therefore does not buy speed with
quality, paying more on every axis we measure and still returning less.

Among the four skill methods the picture is a trade rather than a dominance.
SkillMonitor is the cheapest on wall-clock on every benchmark and the cheapest
on tokens on two of the three; the exception is $\tau^2$-bench, where
progressive disclosure spends 7\% fewer tokens for 3.2 points less accuracy.
The overhead it accepts over the bare agent on GAIA and $\tau^2$-bench is the
cost side of the quality-for-cost trade that Section~\ref{sec:ablations} traces
on AppWorld.

Interventions per task is a readout of the monitor rather than a control on it.
It records how often an extracted applicability condition matched the current
context, and so depends on how often a benchmark revisits a state the offline
pipeline observed failing. 
BFCL-V3 needs the fewest injections per task, 0.13, and gains the most, 18.1
points, so the benchmark with the most room to improve is the one the monitor
intervenes on least. Gains do follow headroom, if weakly
(Table~\ref{tab:main}). BFCL-V3, with 64.8 points of it, recovers 28\%, against
20\% for $\tau^2$-bench and 10\% for GAIA.

\begin{table}[t]
\centering
\caption{Interventions per task on the five benchmark groups, with Qwen3.5-9B
throughout. For SkillMonitor the count is admitted skills and for ExpSeek it is
calls to its experience model. Ratio divides ExpSeek's count by
SkillMonitor's.}
\label{tab:cost-ratio}
\small
\setlength{\tabcolsep}{5pt}
\renewcommand{\arraystretch}{1.06}
\begin{tabular}{@{}lrr@{\hspace{8pt}}r@{}}
\toprule
\textbf{Benchmark} & \textbf{SkillMonitor} & \textbf{ExpSeek} & \textbf{Ratio} \\
\midrule
BFCL-V3 \texttt{multi\_turn\_base} & 0.128 & 4.513 & $35.3\times$ \\
$\tau^2$-bench telecom             & 2.48  & 7.81  & $3.1\times$ \\
$\tau^2$-bench retail              & 2.08  & 5.11  & $2.5\times$ \\
$\tau^2$-bench airline             & 0.34  & 5.42  & $15.9\times$ \\
GAIA                               & 1.03  & 3.17  & $3.1\times$ \\
\bottomrule
\end{tabular}
\end{table}

\begin{figure}[t]
\centering
\includegraphics[width=\columnwidth]{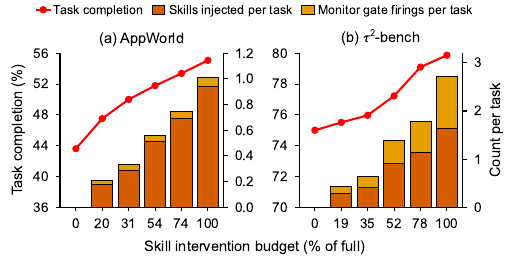}
\caption{Injection budget against score and intervention count. Panel (a) is
AppWorld and panel (b) is $\tau^2$-bench. The $x$ axis of each panel is the
budget its own points deliver, as a percentage of what the full configuration
spends on that benchmark, so both panels are read left to right as the
threshold falls to the operating point. Circles are task completion on the left
axis, averaged over four runs. Bars are per-task counts on the right axis, dark
for skills injected after the judge and light for the monitor's gate firings.}
\label{fig:budget}
\end{figure}

\paragraph{Threshold and injection budget.}
\label{sec:budget}
The monitor threshold $\tau$ determines how many candidate skills reach the
judge, so it sets the intervention budget directly. Figure~\ref{fig:budget}
sweeps $\tau$ with every other component frozen, so that the executing model,
the monitor checkpoint, the judge, the skill library, and the data splits are
identical across points and the threshold is the only variable; panel (a) runs
the measurement on AppWorld and panel (b) on $\tau^2$-bench. We selected a few intermediate thresholds
empirically and measured them alongside the two endpoints, and we report the
budget each one delivers as a fraction of what the full configuration spends.
Every point averages four runs, and all of them reuse the same four seeds, so
the comparison is paired.

The two endpoints reproduce Table~\ref{tab:main} independently. At $\tau=1$ no
candidate clears the threshold, the judge is never called, and the score
returns to the no-skill baseline of 43.60. At $\tau=0.30$, the operating point
reported above, the system injects 0.93 skills per task and reaches 55.08.
Panel (b) reproduces the $\tau^2$-bench column of the same table, from 75.00
with no injection to 79.87 at the full budget.

Within this range the score increases monotonically with the injection budget,
but the marginal value of an injection falls steeply. Moving from 0.18 to 0.29
injections per task adds 2.49 points, about 22 points per injection, whereas
each further injection between 0.29 and 0.93 adds only 7 to 9 points. Because a
lower threshold admits candidates in descending order of monitor score, this
monotone decline is consistent with the score carrying information about
whether an intervention will help, rather than merely recording topical
relatedness to the task.

Two qualifications apply. The sweep holds a single selection rule fixed and
varies only its volume, so it establishes a dose--response relation for that
rule. The
intervention budget is also small throughout. Even at the operating point the
system injects fewer than one skill per task on average, so the measured gains
come from a sparse set of decisions rather than from pervasive guidance.


\section{Conclusion}
\label{sec:conclusion}

We presented SkillMonitor, which treats skill injection as a decision about
whether a reusable procedure applies to the current pre-execution context and
proposed action, rather than the retrieval view that dominates prior work.
Failure attribution turns an unassisted rollout into a specific intervention
point, and condition-guided synthesis converts one such point into supervision
over four classes of context--skill pairs. A 0.6B cross-encoder learns from that
supervision to gate the expensive decision, and an LLM judge then verifies the
shortlist it admits, so that the monitor controls when a second opinion is
sought, the judge controls admission, and the actor remains responsible for the
action.

In our experiment, SkillMonitor improves macro-averaged task completion over
progressive disclosure by 5.42 pp with Qwen3.5-9B and 2.37 pp with
DeepSeek-V4-Flash, and it reaches the best macro-average in both blocks of
Table~\ref{tab:main}, with the larger proportional gain on the weaker model. On
Qwen3.5-9B, matched comparisons show that it uses 22--35\% fewer tokens and
48--59\% less execution time than ExpSeek~\cite{expseek} while scoring higher on
every group where both are measured.


\bibliographystyle{ACM-Reference-Format}
\bibliography{references}

\end{document}